\documentclass[letterpaper]{article} % DO NOT CHANGE THIS
\usepackage{aaai2027}  % DO NOT CHANGE THIS
\usepackage[hyphens]{url}  % DO NOT CHANGE THIS
\usepackage{graphicx} % DO NOT CHANGE THIS
\usepackage{natbib}  % DO NOT CHANGE THIS AND DO NOT ADD ANY OPTIONS TO IT
\usepackage{caption} % DO NOT CHANGE THIS AND DO NOT ADD ANY OPTIONS TO IT
\usepackage{amssymb} 
\usepackage[ruled,linesnumbered,noend]{algorithm2e}
\usepackage{amsmath}
\usepackage{booktabs}
\usepackage{multirow}
\usepackage{threeparttable}
\usepackage[table]{xcolor}
\usepackage{adjustbox}

\newcommand{\Rmnum}[1]{\uppercase\expandafter{\romannumeral #1}}
\title{Counterfactual Complementarity Gating for Infrared and Visible Image Fusion}
\author{
Xue Wang\textsuperscript{\rm 1, \rm 2}, Chengchao Wang\textsuperscript{\rm 3}, Cong Bi \textsuperscript{\rm 2}, Runzhuo Ma \textsuperscript{\rm 4}, Zheng Guan \textsuperscript{\rm 2}, Wenhua Qian \textsuperscript{\rm 2}\corresponding
}
\affiliations{
    \textsuperscript{\rm 1}School of Artificial Intelligence, Nanyang Normal University\\
    \textsuperscript{\rm 2}School of Information Science and Engineering, Yunnan University\\
        \textsuperscript{\rm 3}College of Physics and Information Engineering, Zhaotong University\\
            \textsuperscript{\rm 4}Department of Electrical and Electronic Engineering, Hong Kong Polytechnic University\\
            wangxue2026@nynu.edu.cn,  whqian@ynu.edu.cn
}

\begin{document}

\maketitle

\begin{abstract}
Infrared and visible image fusion aims to integrate complementary thermal
saliency and visible details into a single informative image. Existing
methods, however, often infer complementarity from source similarity or
feature responses, repeatedly reinforcing shared structures while attenuating
weak modality-specific cues. Even when shared and modality-specific
representations are separated, their contributions to the fused output remain
uncontrolled. To address this gap, we propose CoGate, a Counterfactual
Complementarity Gating framework that reformulates fusion as explicit control
of modality-specific contributions. CoGate estimates candidate support for
modality-specific contributions through cross-modal conditional
unpredictability and learns one shared and two modality-specific pathway
representations. The estimated support imposes an evidence-dependent upper
envelope on each learned gate, while shared content is integrated once through
a common pathway. During training, global and regional pathway suppressions keep the factual
gates fixed and require the resulting fused-image changes to be localized
and consistent with the removed source cue. Extensive experiments
demonstrate that CoGate improves fusion quality and better preserves weak
thermal and visible cues. 
\end{abstract}
\begin{links} \textbf{Code--} https://github.com/wang-x-1997/CoGate. \end{links}

\section{Introduction}

Infrared and visible image fusion (IVIF) integrates complementary observations
from heterogeneous sensors into a single image that conveys more information
than either source alone. It supports all-weather surveillance, autonomous
driving, remote sensing, and reconnaissance, as well as downstream tasks such
as object detection, segmentation, and tracking
\cite{10812907,Liu_2025_CVPR,zhang2025omnifuse,zhang2026dpafuse,wang2026efficient,Yang2026Multilevel}.

IVIF has progressed from model-based optimization to deep representation
learning. Model-based approaches preserve source information through
handcrafted priors such as intensity fidelity, gradient transfer, sparsity,
and total variation \cite{10812907}. Learning-based methods employ
autoencoders, convolutional networks, adversarial learning, and Transformers
to learn cross-modal representations and fusion rules
\cite{bi2025cross,wang2025degradation,wang2025pid,li2025a2rnet,Wu_2025_CVPR,Li_2026_CVPR}, while recent work further introduces generative
priors, semantic supervision, or textual prompts to improve perceptual quality
and task utility \cite{tang2025mask,tang2026controlfusion,wang2026rethinking,liu2026bridging}. Despite these
advances, most methods share a common paradigm: \emph{the fused image is
optimized for source consistency, while complementarity is expected to emerge
implicitly from feature selection, attention weighting, or reconstruction
objectives.}

However, statistical correspondence is not equivalent to complementarity.
Structures strongly correlated across modalities, such as common edges and
contours, receive high responses from both branches and tend to be repeatedly
emphasized. In contrast, information primarily available in one modality but
weak in response, such as a faint thermal target or subtle visible texture in
a dark region, contributes little to source-consistency objectives and is
easily attenuated. We refer to this discrepancy between correlation-driven
selection and modality-specific usefulness as the
\emph{correlation--complementarity mismatch}.

\begin{figure}[t]
\centering
\includegraphics[width=0.46\textwidth]{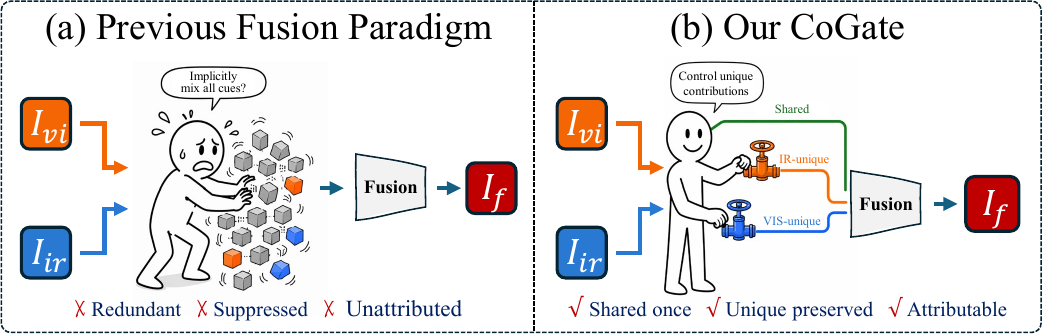}
\caption{\emph{Left:} Existing fusion paradigms infer complementarity
implicitly, risking reinforced shared structures, suppressed
modality-specific cues, and unselective source injection.
\emph{Right:} CoGate estimates candidate support, regulates where and how
strongly source-specific cues enter the fused image, and tests their effects
through controlled pathway suppression.}
\label{fig1}
\end{figure}

Two lines of research have sought to make complementarity more explicit.
Decomposition-based methods separate the inputs into shared and
modality-specific representations
\cite{liu2024promptfusion}, yet the separation is
typically driven by correlation, frequency, or statistical independence
criteria. A statistically distinct representation is not thereby guaranteed
to contribute to the fused output: it may be ignored, overwhelmed by shared
structures, or injected where supporting evidence is weak. More recently,
Wang et al.~\shortcite{wang2026multi} introduced input-level interventions,
including complementary masking and modality dropout, to select features
whose importance remains stable under structured perturbations, thereby
reducing reliance on spurious correlations. Intervention there serves feature
selection rather than contribution control: stability under perturbation
neither distinguishes shared from modality-specific contributions nor
regulates how an individual pathway enters the output. The unresolved problem
is therefore not merely to identify distinct or stable features, but to
control whether, where, and to what extent each modality-specific pathway
contributes to fusion.

To address this challenge, we propose CoGate, a Counterfactual
Complementarity Gating framework built on the insight that statistical
distinctness or perturbation stability alone does not warrant contribution.
CoGate estimates candidate support for modality-specific contributions
through cross-modal conditional unpredictability, learns shared and
modality-specific pathway representations, and uses the support to impose an
upper envelope on each learned gate. Shared content is integrated once through
a common pathway. During training, global and regional interventions suppress
one modality-specific pathway at a time with the factual gates held fixed,
encouraging output responses to be spatially localized and directionally
consistent with the removed content. 
The main contributions of this work are summarized as follows:
\begin{itemize}

\item We identify the correlation--complementarity mismatch and the
separation--contribution gap, and recast IVIF as contribution-controlled
integration rather than source-consistency optimization alone.

\item We propose CoGate, which estimates candidate support from cross-modal
conditional unpredictability and uses it to constrain learned contribution
gates. This separates support estimation from adaptive contribution strength,
preserving weak modality-specific cues while limiting redundant reinjection
of shared structures.
\item We develop global and regional pathway suppressions that constrain how
each source-specific cue affects the fused image, enabling localized
contribution analysis without test-time overhead.

\end{itemize}

\section{Related Work}

\subsection{Complementarity Modeling and Decomposition in IVIF}

Existing IVIF methods usually operationalize complementarity through similarity between the fused image and the source images. Model-based methods encode such similarity using handcrafted priors, including sparse, low-rank, and multi-scale representations \cite{li2024contourlet}, whereas learning-based methods enforce it through reconstruction losses, correlation-based feature selection, adversarial constraints, semantic supervision, or generative priors \cite{li2026multi,li2026text,guan2026domain,xin2026interpretable,li2026drfusion,li2025difiisr}. Although these approaches have substantially improved fusion quality, complementary information remains an indirect outcome of source-consistency optimization  \cite{wang2026beyond,wang2026integral}.

More explicit approaches follow two directions. Decomposition-based methods separate sources into shared and modality-specific components, from frequency or low-rank base-detail decomposition \cite{he2023degradation} to two-branch representations with correlation, contrastive, or mutual-information constraints \cite{zhao2023cddfuse,xu2022cufd,zhu2022clf,liu2024promptfusion}. However, separated components are not guaranteed to be used properly: they may be ignored, overwhelmed by shared structures, or introduced into unsupported regions. Alternatively, direct modulation regulates feature contributions via dynamic gating, attention selection, or uncertainty weighting \cite{luo2026cudiff,jiang2026phyfusion}, yet relies on learned feature responses where strong but redundant activations can dominate. CoGate connects decomposition with contribution regulation by bounding each modality-specific gate with an evidence map estimated independently of the fusion objective and detached during fusion optimization. The fusion network can therefore use the evidence to regulate pathway contributions but cannot reshape it to favor the current fusion loss. Global and regional interventions further constrain the resulting pathway responses to be spatially localized and directionally consistent.

\subsection{Intervention-Based Learning for IVIF}

Causal reasoning and counterfactual intervention have been introduced into
vision to distinguish task-relevant factors from spurious correlations,
supporting robust representation learning, debiased recognition, and
weakly supervised localization
\cite{ye2025medcfvqa,chen2026catok}.
Rather than relying only on observational associations, these methods
examine how model outputs change under controlled modifications of selected
inputs or representations.
Related ideas have recently been explored in IVIF. Causality-driven
fusion~\cite{ma2026causality} treats scene bias as a confounder and applies
back-door adjustment to fusion-weight learning, while
Wang et al.~\shortcite{wang2026multi} use input masking and modality dropout to
select features stable under structured perturbations. These methods use
causal or intervention-based reasoning primarily to improve robustness.
CoGate instead intervenes on modality-specific fusion pathways, using the
induced change in the fused image to regulate whether their contributions
are localized and consistent with the removed source information.

\section{Methodology}
\label{sec:method}

\subsection{Problem Formulation}
\label{sec:problem_formulation}

\begin{figure*}[t!]
\centering
\includegraphics[width=0.95\textwidth]{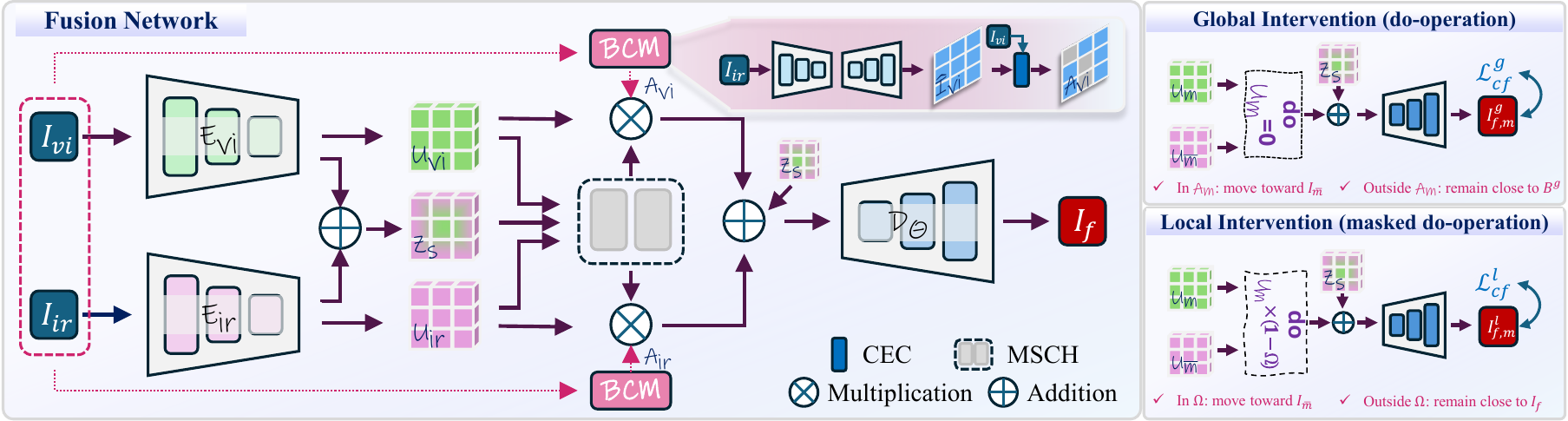}
\caption{Overview of CoGate. Candidate support maps guide the selective
integration of infrared- and visible-specific cues through gated pathways,
while global and regional interventions constrain their effects on the
fused image.}
\label{fig2}
\end{figure*}

Given a registered infrared image $I_{ir}$ and visible image $I_{vi}$, IVIF
seeks a fused image
\begin{equation}
I_f=\mathcal{H}_{\Theta}(I_{ir},I_{vi}).
\end{equation}
Existing methods typically learn $\mathcal{H}_{\Theta}$ by constraining the
appearance of $I_f$ against the two sources, leaving complementarity to emerge
implicitly from feature selection, attention weighting, or reconstruction.
Although such objectives preserve intensity and texture, they do not
distinguish shared content from modality-specific contributions. A strong
feature response therefore does not necessarily imply a complementary
contribution.

We instead formulate IVIF around four coupled fusion decisions:
\emph{where a source-specific cue is supported ($A_m$), what representation
carries it ($U_m$), how strongly it is injected ($G_m$), and how the fused
image changes when it is removed ($I_{f,m}^{cf}$)}, where
$m\in\{ir,vi\}$. Together, they determine which infrared and visible cues
enter the fused image, at what strength, and with what spatial effect.

As shown in Fig.~\ref{fig2}, the input pair is encoded into one shared and two
modality-specific pathway representations,
\begin{equation}
(Z_s,U_{ir},U_{vi})=\mathcal{E}_{\Theta}(I_{ir},I_{vi}),
\label{eq:latent_split}
\end{equation}
which, together with the evidence maps, define the factual fusion operator
\begin{equation}
I_f=\mathcal{F}_{\Theta}(Z_s,U_{ir},U_{vi};A_{ir},A_{vi}).
\label{eq:factual_operator}
\end{equation}
Here, the evidence maps condition the upper envelopes of the pathway gates,
while the gates determine the realized contribution strengths.

At the decoder, Eq.~\eqref{eq:factual_operator} induces a deterministic structural causal model in which the factual gates, $Z_s$, and $\mathcal{D}_\Theta$ are held fixed while replacing only $U_m$ via $\mathrm{do}(U_m \leftarrow (1-\mathcal{M})\odot U_m)$. Unlike dropout, which encourages output invariance, the factual and intervention branches therefore differ only in the selected pathway:
\begin{equation}
I_{f,m}^{cf}(\mathcal{M})=\mathcal{D}_{\Theta}\Big(
Z_s+G_m\odot\big[(1-\mathcal{M})\odot U_m\big]
+G_{\bar m}\odot U_{\bar m}\Big),
\label{eq:counterfactual_response}
\end{equation}
where $\bar m$ denotes the complementary modality. Inside the intervened
region, $I_{\bar m}$ serves as a directional training anchor; outside it, the
output is encouraged to remain stable. It is not treated as physical
counterfactual ground truth.

\subsection{Complementarity Evidence and Representation Learning}
\label{sec:complementarity_learning}

We instantiate $\mathcal{E}_{\Theta}$ with two coordinated branches: a
pixel-space branch estimates candidate support for modality-specific
contributions, while a feature-space branch learns the corresponding pathway
representations.

The evidence branch uses cross-modal conditional predictability as a proxy.
Structures well explained by the complementary modality tend to yield small
prediction errors, whereas poorly predicted structures may indicate
modality-specific content. Two lightweight U-Nets~\cite{ronneberger2015u}
realize the bidirectional mappings
$\hat I_{ir}=P_{ir\leftarrow vi}(I_{vi})$ and
$\hat I_{vi}=P_{vi\leftarrow ir}(I_{ir})$, trained with an $\ell_1$
reconstruction loss $\mathcal{L}_{pred}$. The residual
$R_m=|I_m-\hat I_m|$, however, also contains ordinary prediction error and
would overestimate complementarity in noisy or globally difficult regions.
We therefore smooth it as $S_m=G_{\sigma}*R_m$ and calibrate it against its
within-image baseline:
\begin{equation}
A_m
=
\frac{\left[S_m-\mu_m\right]_{+}}
{\left\|\left[S_m-\mu_m\right]_{+}\right\|_{\infty}+\epsilon},
\qquad
\mu_m=\operatorname{Mean}(S_m),
\label{eq:cec}
\end{equation}
where $[\cdot]_{+}$ denotes rectification. Residuals below the within-image
mean are treated as ordinary prediction variation. Because large residuals
may also arise from sensor noise, residual misregistration, or limited
predictor capacity, $A_m$ is interpreted as a conservative candidate-support
map rather than a detector of modality-specific content. In all subsequent
computation, it enters as the detached map
$\bar A_m=\operatorname{sg}(A_m)$. The fusion and intervention objectives may
use this evidence but cannot reshape it, keeping its estimation independent
of the preferred fusion output.

In parallel, two modality-specific encoders parameterize
$(Z_s^{m},U_m)=E_m(I_m)$, with the common representation
$Z_s=\tfrac{1}{2}(Z_s^{ir}+Z_s^{vi})$. All representations preserve the input
resolution and remain spatially aligned with $\bar A_m$. To discourage
degenerate information allocation, the shared representations are aligned by
$\mathcal{L}_{shared}=\|Z_s^{ir}-Z_s^{vi}\|_1$, while the statistical
dependence among $(U_{ir},U_{vi})$, $(Z_s,U_{ir})$, and $(Z_s,U_{vi})$ is
reduced using the CLUB mutual-information upper bound
$\mathcal{L}_{MI}$~\cite{cheng2020club}. The joint grounding objective is
\begin{equation}
\mathcal{L}_{id}
=
\lambda_{pred}\mathcal{L}_{pred}
+
\lambda_{shared}\mathcal{L}_{shared}
+
\lambda_{MI}\mathcal{L}_{MI}.
\label{eq:identification_loss}
\end{equation}
Under this objective, $U_{ir}$ and $U_{vi}$ serve as candidate
source-specific fusion pathways rather than an identifiable semantic
decomposition, while $\bar A_m$ indicates where their cues may enter the
fused image.

\subsection{Evidence-Bounded Contribution Gating}
\label{sec:evidence_bounded_gating}

Learning candidate modality-specific representations does not guarantee their
proper use. Direct aggregation allows residual shared structures to re-enter
through multiple pathways, whereas conventional attention may favor strong
responses regardless of their complementarity. CoGate therefore separates where a source cue may enter the fused image from
how strongly it should be injected.
A modality-specific head $\Gamma_m$ predicts:
\begin{equation*}
Q_m=\sigma\!\left(
\Gamma_m(\operatorname{Cat}(Z_s,U_{ir},U_{vi}))
\right)\in[0,1],
\end{equation*}
which is modulated by the detached evidence:
\begin{equation}
G_m
=
\left[\varepsilon_g+(1-\varepsilon_g)\bar A_m\right]\odot Q_m,
\label{eq:evidence_gate}
\end{equation}
where $\varepsilon_g$ is a small tolerance factor. Detaching $\bar A_m$
prevents the fusion and intervention objectives from reshaping the evidence
to accommodate their preferred outputs. Since $Q_m\in[0,1]$, the exact bound
is
\begin{equation*}
G_m\leq\varepsilon_g+(1-\varepsilon_g)\bar A_m.
\end{equation*}
Thus, $\bar A_m$ defines a soft evidence-dependent upper envelope rather than
a hard support mask. When $\bar A_m=0$, the pathway is limited by
$\varepsilon_g$; stronger evidence permits a larger contribution, while
$Q_m$ may still reject redundant content. The factual fusion is
\begin{equation}
Z_f=Z_s+G_{ir}\odot U_{ir}+G_{vi}\odot U_{vi},
\qquad
I_f=\mathcal{D}_{\Theta}(Z_f),
\label{eq:factual_fusion}
\end{equation}
where $\mathcal{D}_{\Theta}$ is a lightweight convolutional decoder. Shared
content is written once through $Z_s$, while modality-specific contributions
enter only through their gated pathways.

\begin{algorithm}[t]
\caption{Two-Stage Training of CoGate}
\label{alg:cogate_training}
\KwIn{Training pairs $\{(I_{ir},I_{vi})\}$; epochs $T_w, T$}

\For{epoch $e=1$ \KwTo $T$ and iteration $t$}{
    Predict $\hat I_{ir}, \hat I_{vi}$; compute $A_{ir}, A_{vi}$ via Eq.~\eqref{eq:cec}\;
    Encode $(Z_s^{ir},U_{ir}), (Z_s^{vi},U_{vi})$; form $Z_s$; compute $\mathcal{L}_{id}$ via Eq.~\eqref{eq:identification_loss}\;
    \eIf{$e\leq T_w$}{
        \textbf{Stage I:} update predictors and encoders with $\mathcal{L}_{id}$\;
    }{
        Form $\bar A_m=\operatorname{sg}(A_m)$; compute $G_m, I_f$ via Eq.~\eqref{eq:factual_fusion}\;
        Compute $I_{f,m}^{g}=I_{f,m}^{cf}(\mathbf{1})$ and $\mathcal{L}_{cf}^{g}$ for $m\in\{ir,vi\}$ via Eq.~\eqref{eq:global_cf_loss}\;
        Alternate $m_t\in\{ir,vi\}$; sample $\Omega_{m_t}\sim\mathcal{S}(\bar A_{m_t})$\;
        Compute $I_{f,m_t}^{l}=I_{f,m_t}^{cf}(\Omega_{m_t})$ and $\mathcal{L}_{cf}^{l}(t)$ via Eq.~\eqref{eq:local_cf_loss}\;
        \textbf{Stage II:} update main network with $\mathcal{L}$ via Eq.~\eqref{eq:total_loss}\;
    }
    Update CLUB estimators on detached representations\;
}
\end{algorithm}

\begin{table*}[t]
\centering

\begin{threeparttable}
\scriptsize
\renewcommand{\arraystretch}{1.12}
\setlength{\tabcolsep}{3pt}

% The table is automatically reduced only when it exceeds the available width.
\begin{adjustbox}{max width=\linewidth,center}
\begin{tabular}{
    l
    ccccc
    ccccc
    ccccc
}
\toprule

\multirow{2}{*}{\textbf{Method}}
&
\multicolumn{5}{c}{\textbf{TNO}}
&
\multicolumn{5}{c}{\textbf{MSRS}}
&
\multicolumn{5}{c}{\textbf{M$^3$FD}}
\\

\cmidrule(lr){2-6}
\cmidrule(lr){7-11}
\cmidrule(lr){12-16}

&
$\mathrm{MI}\uparrow$
&
$Q^{AB/F}\uparrow$
&
$\mathrm{FMI}\uparrow$
&
$Q_{\mathrm{NCIE}}\uparrow$
&
$Q_Y\uparrow$

&
$\mathrm{MI}\uparrow$
&
$Q^{AB/F}\uparrow$
&
$\mathrm{FMI}\uparrow$
&
$Q_{\mathrm{NCIE}}\uparrow$
&
$Q_Y\uparrow$

&
$\mathrm{MI}\uparrow$
&
$Q^{AB/F}\uparrow$
&
$\mathrm{FMI}\uparrow$
&
$Q_{\mathrm{NCIE}}\uparrow$
&
$Q_Y\uparrow$
\\

\midrule

LDFusion~\cite{wang2025infrared}
& 1.4219 & 0.2433 & 0.8877 & 0.8034 & 0.4028
& 1.2907 & 0.2578 & 0.8991 & 0.8029 & 0.3438
& 1.9050 & 0.2848 & 0.8763 & 0.8047 & 0.3804
\\

DDBFusion~\cite{zhang2025ddbfusion}
& 1.9837 & 0.3500 & 0.8659 & 0.8045 & 0.6199
& 2.1186 & 0.3713 & 0.9011 & 0.8048 & 0.6707
& 2.5547 & 0.3622 & 0.8687 & 0.8063 & 0.5663
\\

FreeFusion~\cite{zhao2025freefusion}
& 2.0173 & 0.4103 & 0.8768 & 0.8044 & 0.6652
& 1.9964 & 0.4073 & 0.9125 & 0.8049 & 0.3663
& 2.6801 & 0.5273 & 0.8770 & 0.8066 & 0.6796
\\

GIFNet~\cite{cheng2025one}
& 1.9970 & 0.3446 & 0.8797 & 0.8045 & 0.6304
& 1.9005 & 0.3924 & 0.9135 & 0.8041 & 0.6173
& 2.6393 & 0.4327 & 0.8749 & 0.8065 & 0.5827
\\

CrossFuse~\cite{li2024crossfuse}
& 2.9055 & 0.4027 & \underline{0.8960} & \underline{0.8077} & 0.7104
& 3.1587 & 0.5560 & 0.9246 & 0.8100 & 0.8177
& 3.4684 & \underline{0.5499} & \underline{0.8934} & 0.8096 & \underline{0.7499}
\\

LUT-Fuse~\cite{yi2025lut}
& \underline{3.1546} & 0.4032 & 0.8770 & 0.8076 & 0.6939
& 4.0255 & 0.5795 & 0.9209 & 0.8133 & 0.8610
& \underline{3.7570} & 0.4461 & 0.8724 & \underline{0.8104} & 0.5830
\\

ISF~\cite{wang2026multi}
& 1.6399 & \underline{0.4230} & 0.8839 & 0.8038 & \underline{0.7170}
& 2.2682 & 0.5454 & 0.9124 & 0.8052 & 0.7759
& 2.5545 & 0.5121 & 0.8745 & 0.8062 & 0.7048
\\

A2RNet~\cite{li2025a2rnet}
& 2.7141 & 0.2892 & 0.8926 & 0.8064 & 0.5498
& 3.2049 & 0.4161 & 0.9104 & 0.8091 & 0.6610
& 3.4051  & 0.3018  & 0.8772 & 0.8088 & 0.4660 
 	 	
\\

EMMA~\cite{zhao2024equivariant}
& 2.7452 & 0.4040 & 0.8908 & 0.8066 & 0.6856
& \underline{4.4004} & \underline{0.6250} & \underline{0.9260}
& \underline{0.8173} & \underline{0.9073}
& 3.5601 & 0.5251 & 0.8864 & 0.8099 & 0.6470
\\

LRRNet~\cite{li2023lrrnet}
& 2.5501 & 0.3459 & 0.8876 & 0.8061 & 0.6388
& 2.9081 & 0.4467 & 0.9184 & 0.8082 & 0.5725
& 2.7805 & 0.4845 & 0.8882 & 0.8068 & 0.6439
\\

CAMF~\cite{tang2023camf}
& 2.0160 & 0.3274 & 0.8890 & 0.8045 & 0.5736
& 1.8534 & 0.3131 & 0.9081 & 0.8042 & 0.3763
& 2.7557 & 0.3489 & 0.8767 & 0.8070 & 0.5322
\\

\midrule

\textbf{Ours}
& \textbf{3.2224} & \textbf{0.5319} & \textbf{0.9026}
& \textbf{0.8083} & \textbf{0.8458}
& \textbf{4.6351} & \textbf{0.6521} & \textbf{0.9302}
& \textbf{0.8192} & \textbf{0.9250}
& \textbf{4.2349} & \textbf{0.6278} & \textbf{0.9010}
& \textbf{0.8133} & \textbf{0.8844}
\\
\bottomrule
\end{tabular}
\end{adjustbox}
\end{threeparttable}
\caption{Quantitative comparison with SOTA methods on the TNO, MSRS, and M$^3$FD datasets. The best and second-best results are highlighted in
\textbf{boldface} and \underline{underlining}, respectively.}
\label{tab:quantitative_comparison}
\end{table*}

\begin{figure*}[t]
\centering
\includegraphics[width=0.98\textwidth]{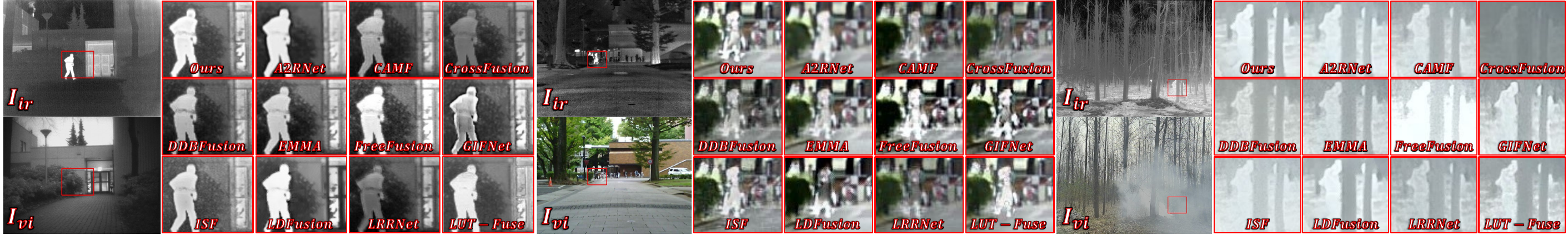} % Reduce the figure size so that it is slightly narrower than the column.
\caption{Qualitative comparisons between our method and SOTA methods on the three datasets.}
\label{fig3}
\end{figure*}

\subsection{Intervention-Guided Fusion Learning}
\label{sec:counterfactual_learning}

The gates constrain the maximum admitted contribution as a function of the
evidence, but do not specify how the output should respond when a pathway is
removed. We therefore introduce global and regional model-internal
interventions during training. The global objective prevents a modality-specific pathway from being ignored
by the fusion decoder, whereas the regional objective confines its influence
to the supported cue region and keeps the remaining fused image stable. Throughout this section, \emph{counterfactual}
refers to the output under controlled pathway suppression, not to causal
identification of the physical image-formation process. All interventions act
only on $U_m$, with the evidence maps and factual gates held fixed.

The global intervention removes the entire pathway,
$I_{f,m}^{g}=I_{f,m}^{cf}(\mathbf{1})$. Although the suppression is global,
its expected response is weighted by the detached evidence. Within
$\bar A_m$, the output is encouraged to shift toward the complementary-source
anchor; elsewhere, it is stabilized by a fixed fusion anchor:
\begin{equation}
\begin{aligned}
\mathcal{L}_{cf}^{g}
=
\sum_{m\in\{ir,vi\}}
\Big(
&\left\|\bar A_m\odot
\big(I_{f,m}^{g}-I_{\bar m}\big)\right\|_1
\\
+&\left\|(1-\bar A_m)\odot
\big(I_{f,m}^{g}-B^{g}\big)\right\|_1
\Big),
\end{aligned}
\label{eq:global_cf_loss}
\end{equation}
where $B^{g}=\max(I_{ir},I_{vi})$ is fixed and non-learned. It serves as a
stabilizing anchor rather than counterfactual ground truth, preventing the
global branch from following a simultaneously changing reference.

Global suppression ensures that the fused image depends on each
source-specific pathway, but does not prevent its influence from spreading
to unrelated regions. The regional intervention therefore
constrains locality. At iteration $t$, the modality $m_t\in\{ir,vi\}$ is
selected by alternation, and a binary region
$\Omega_{m_t}\sim\mathcal{S}(\bar A_{m_t})$ is sampled from connected
components thresholded one standard deviation above the evidence mean.
Components are weighted by their mean evidence and bounded in area to prevent
the regional intervention from degenerating into a global one. Defining
$I_{f,m_t}^{l}=I_{f,m_t}^{cf}(\Omega_{m_t})$, the per-iteration regional loss
is
\begin{equation}
\begin{aligned}
\mathcal{L}_{cf}^{l}(t)
=
&\left\|\Omega_{m_t}\odot
\big(I_{f,m_t}^{l}-I_{\bar m_t}\big)\right\|_1
\\
+&\left\|(1-\Omega_{m_t})\odot
\big(I_{f,m_t}^{l}-\operatorname{sg}(I_f)\big)\right\|_1 .
\end{aligned}
\label{eq:local_cf_loss}
\end{equation}
The first term provides a directional surrogate within the sampled region,
while the second preserves the detached factual output outside it. The
intervention objective at iteration $t$ is
\begin{equation*}
\mathcal{L}_{cf}(t)
=
\lambda_g\mathcal{L}_{cf}^{g}
+
\lambda_l\mathcal{L}_{cf}^{l}(t).
\end{equation*}

\subsection{Progressive Optimization}
\label{sec:optimization}

Intervention-guided contribution learning requires sufficiently stable
evidence maps. If imposed from the outset, the network could satisfy the
intervention objectives by reallocating arbitrary information to $U_m$ or by
exploiting unstable support estimates. Training therefore separates evidence
warm-up from contribution-constrained fusion.

\paragraph{Stage I: evidence warm-up.}
 For the first $T_w$ epochs, $\mathcal{L}_{id}$ warms up the cross-modal predictors and stabilizes the candidate-support maps. Without fusion supervision, the modality-specific channels remain inactive during Stage I and are activated in Stage II once $\mathcal{L}_{fus}$ and $\mathcal{L}_{cf}$ are introduced, as detailed in the \emph{Appendix}.

\paragraph{Stage II: contribution-constrained fusion.}
Once the support estimates have stabilized, the factual fusion and
intervention branches are jointly optimized using
\begin{equation}
\mathcal{L}
=
\mathcal{L}_{fus}
+
\lambda_{cf}\mathcal{L}_{cf}(t)
+
\mathcal{L}_{id},
\label{eq:total_loss}
\end{equation}
where
\begin{equation*}
\mathcal{L}_{fus}
=
\|I_f-\max(I_{ir},I_{vi})\|_1
+
\lambda_{\nabla}
\|\nabla I_f-\max(\nabla I_{ir},\nabla I_{vi})\|_1
\end{equation*}
supervises the factual output using intensity and Sobel-gradient fidelity.
Both global interventions are evaluated at every iteration. The regional
interventions alternate between modalities, giving each pathway the same
number of regional updates while evaluating only one regional branch per
iteration. The CLUB estimators are optimized separately using detached
representations. At inference, only the factual pathway in
Eq.~\eqref{eq:factual_fusion} is executed, introducing no intervention-related
test-time overhead. Algorithm~\ref{alg:cogate_training} summarizes the
training procedure.

\section{Experiments}
\subsection{Experimental Settings}
All experiments are implemented in PyTorch on an NVIDIA RTX 4090 GPU. CoGate is trained on the MSRS training set~\cite{tang2022piafusion}. During training, random cropping and horizontal flipping are applied to construct 6,000 image pairs of size $128\times128$, while RoadScene~\cite{xu2020u2fusion} is used as the validation set for model selection. The model is trained for
120 epochs with a batch size of 8, of which the first $T_w=20$ epochs
perform complementarity grounding (Stage I) before the full objective is
activated (Stage II). Both the main network and the CLUB estimators use
Adam with an initial learning rate of $1\times10^{-4}$; the main network
follows cosine annealing. The loss weights are
$\lambda_{pred}=1$, $\lambda_{shared}=0.5$, $\lambda_{MI}=0.01$,
$\lambda_{cf}=2$, and $\lambda_{\nabla}=10$.

\subsection{Infrared and Visible Image Fusion}

CoGate is evaluated on the MSRS test set and, without fine-tuning, on
TNO~\cite{toet2017tno} and M$^3$FD~\cite{liu2022target} to assess
cross-dataset generalization. We compare it with eleven recent IVIF
methods: LDFusion~\cite{wang2025infrared},
DDBFusion~\cite{zhang2025ddbfusion},
FreeFusion~\cite{zhao2025freefusion},
GIFNet~\cite{cheng2025one},
CrossFuse~\cite{li2024crossfuse},
LUT-Fuse~\cite{yi2025lut},
ISF~\cite{wang2026multi},
A2RNet~\cite{li2025a2rnet},
EMMA~\cite{zhao2024equivariant},
LRRNet~\cite{li2023lrrnet}, and
CAMF~\cite{tang2023camf}. Performance is measured using five widely
adopted metrics, MI, $Q^{AB/F}$, FMI, $Q_{\mathrm{NCIE}}$, and $Q_Y$,
for which higher values indicate better performance~\cite{10812907}.

\textbf{\emph{Quantitative comparison.}}
Table~\ref{tab:quantitative_comparison} reports the quantitative results.
CoGate ranks first on all five metrics across the three datasets. Its
advantages are most pronounced in MI, $Q^{AB/F}$, and $Q_Y$, whereas the
margins in FMI and $Q_{\mathrm{NCIE}}$ are smaller because these scores are
more tightly clustered. The concurrent improvements in MI and $Q^{AB/F}$
indicate stronger information retention and edge transfer. This advantage
also holds on TNO and M$^3$FD, which are evaluated without fine-tuning. 
\textbf{\emph{Qualitative comparison.}}
Fig.~\ref{fig3} presents representative scenes in which several competing
methods attenuate faint thermal targets, oversaturate salient regions, or
introduce boundary artifacts. CoGate retains the highlighted targets while
preserving the surrounding textures and structural boundaries.

\begin{table}[t]
\centering

\begin{threeparttable}
\scriptsize
\renewcommand{\arraystretch}{1.12}
\setlength{\tabcolsep}{3pt}
\begin{adjustbox}{max width=\linewidth,center}
\begin{tabular}{c cccccc cccc}
\toprule
\multirow{2}{*}{\textbf{Config.}}
& \multicolumn{6}{c}{\textbf{Components}}
& \multicolumn{4}{c}{\textbf{Metric}} \\
\cmidrule(lr){2-7}\cmidrule(lr){8-11}
& $\mathcal{L}_{MI}$ & $A_m$ & $G_m$ & Bnd
& $\mathcal{L}_{cf}^{g}$ & $\mathcal{L}_{cf}^{l}$
& $\mathrm{MI}\uparrow$ & $Q^{AB/F}\uparrow$
& $\mathrm{FMI}\uparrow$ & $Q_Y\uparrow$ \\
\midrule
\Rmnum{1}   &            & \checkmark & \checkmark & \checkmark & \checkmark & \checkmark
& 3.1668 & 0.4582 & 0.8556 & 0.7668 \\
\Rmnum{2}   & \checkmark &            & \checkmark & \checkmark & \checkmark & \checkmark
& 3.1762 & 0.4472 & 0.8492 & 0.7575 \\
\Rmnum{3}   & \checkmark & \checkmark &            & --         & \checkmark & \checkmark
& 3.1159 & 0.4762 & 0.8539 & \textbf{0.8001} \\
\Rmnum{4}   & \checkmark & \checkmark & \checkmark &            & \checkmark & \checkmark
& 3.1256 & 0.4824 & 0.8552 & 0.7941 \\
\Rmnum{5}   & \checkmark & \checkmark & \checkmark & \checkmark &            &
& 2.6162 & 0.4615 & 0.8518 & 0.7413 \\
\Rmnum{6}   & \checkmark & \checkmark & \checkmark &            &            &
& 3.1289 & 0.4911 & 0.8574 & 0.7900 \\
\Rmnum{7}   & \checkmark & \checkmark & \checkmark & \checkmark & \checkmark &
& 3.1787 & 0.4563 & 0.8555 & 0.7549 \\
\Rmnum{8}   & \checkmark & \checkmark & \checkmark & \checkmark &            & \checkmark
& 3.0664 & 0.4592 & 0.8529 & 0.7554 \\
\midrule

\textbf{Ours} & \checkmark & \checkmark & \checkmark & \checkmark & \checkmark & \checkmark
& \textbf{3.2559} & \textbf{0.4940} & \textbf{0.8591} & 0.7867 \\
\bottomrule
\end{tabular}
\end{adjustbox}
\end{threeparttable}
\caption{Ablation study on RoadScene. The best results are in \textbf{boldface}.}
\label{tab:ablation}
\end{table}

\begin{table}[t]
\centering

\begin{threeparttable}
\scriptsize
\renewcommand{\arraystretch}{1.12}
\setlength{\tabcolsep}{4pt}
\begin{adjustbox}{max width=\linewidth,center}
\begin{tabular}{c cccc ccc}
\toprule
\multirow{2}{*}{\textbf{Config.}}
& \multicolumn{4}{c}{\textbf{Components}}
& \multicolumn{3}{c}{\textbf{Fusion Response}} \\
\cmidrule(lr){2-5}\cmidrule(lr){6-8}
& $A_m$ & Bnd & $\mathcal{L}_{cf}^{g}$ & $\mathcal{L}_{cf}^{l}$
& $\mathrm{LocS}\uparrow$ & $\mathrm{DirS}\uparrow$
& $\mathrm{RMag}$ \\
\midrule
\Rmnum{2}     &            & \checkmark & \checkmark & \checkmark
& 0.9321 & 0.4026 & 0.2033 \\
\midrule
\Rmnum{6}     & \checkmark &            &            &
& 0.8325 & 0.6739 & 0.2568 \\
\Rmnum{5}     & \checkmark & \checkmark &            &
& 0.8344 & 0.0129 & 0.0285 \\
\Rmnum{4}     & \checkmark &            & \checkmark & \checkmark
& 0.8976 & 0.8662 & 0.2950 \\
\midrule
\Rmnum{7}     & \checkmark & \checkmark & \checkmark &
& 0.8986 & 0.4335 & 0.1171 \\
\Rmnum{8}     & \checkmark & \checkmark &            & \checkmark
& 0.8858 & 0.4650 & 0.1146 \\
\midrule

\textbf{Ours} & \checkmark & \checkmark & \checkmark & \checkmark
& 0.9107 & 0.5972 & 0.1546 \\
\bottomrule
\end{tabular}
\end{adjustbox}
\end{threeparttable}
\caption{Fusion-response diagnostics on RoadScene under pathway suppression.
LocS and DirS are interpreted jointly with RMag because normalized scores
are unreliable for near-zero responses.}

\label{tab:ablation_behavior}
\end{table}

\begin{figure}[t!]
\centering
\includegraphics[width=0.46\textwidth]{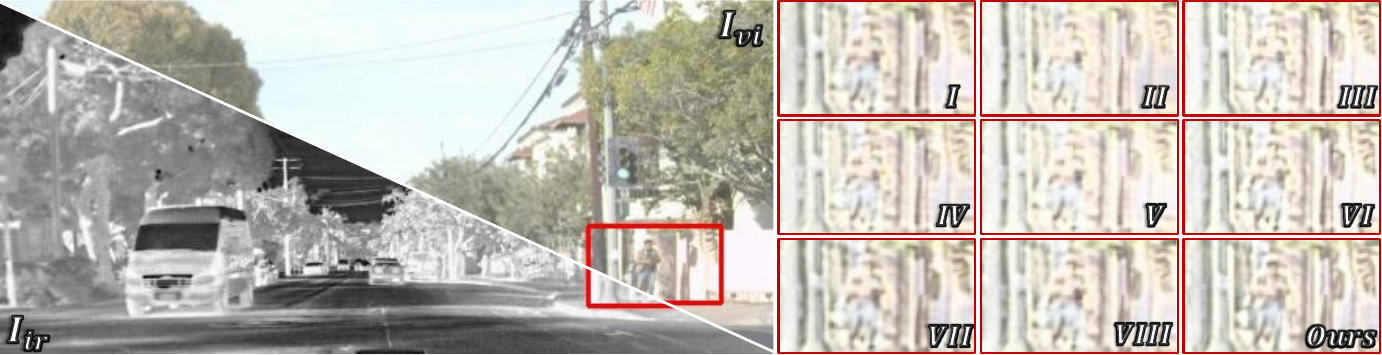} % Reduce the figure size so that it is slightly narrower than the column.
\caption{Qualitative comparison of the ablation configurations.}
\label{fig:ablation_qual} 
\end{figure}

\begin{figure}[t]
\centering
\includegraphics[width=0.46\textwidth]{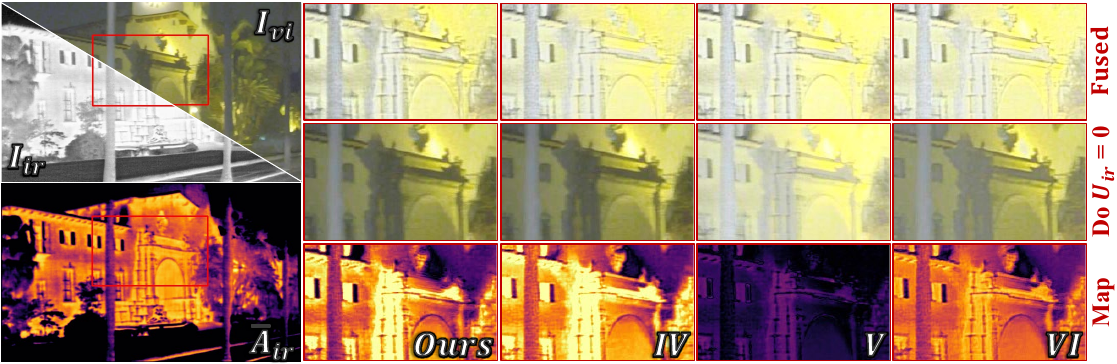} % Reduce the figure size so that it is slightly narrower than the column.
\caption{\emph{Left:} Source pair and infrared candidate-support map
$\bar A_{ir}$. \emph{Right:} Factual fused image (top), fused image after
suppressing the infrared-specific pathway (middle), and the induced change
$|I_f-I_{f,ir}^{g}|$ (bottom). The full model preserves the weak thermal cue
through a localized infrared contribution; (\Rmnum{4}) over-responds,
(\Rmnum{5}) is nearly inert, and (\Rmnum{6}) responds diffusely.}
\label{fig:cf_panel}
\end{figure}

\begin{figure}[t!]
\centering
\includegraphics[width=0.46\textwidth]{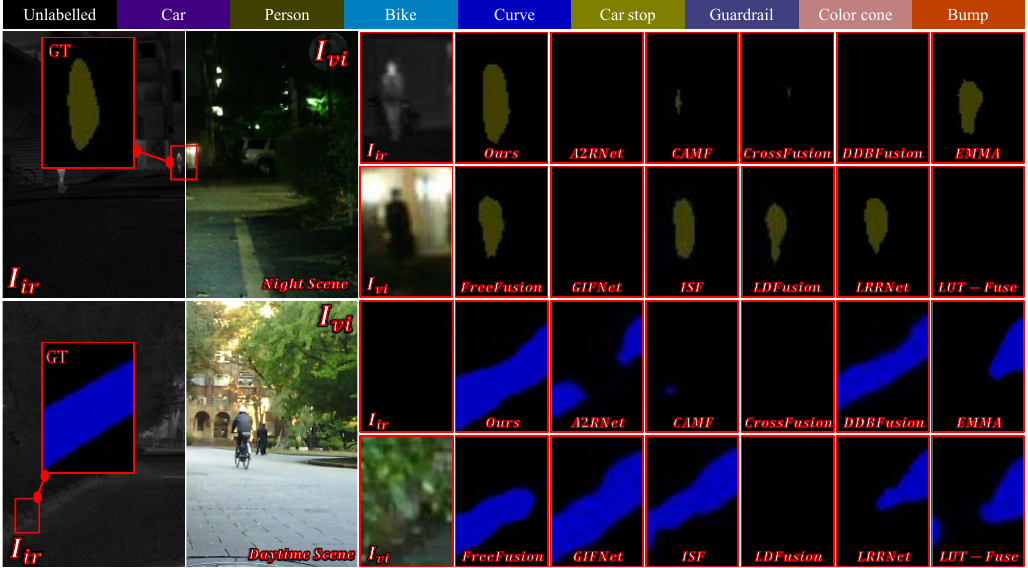} % Reduce the figure size so that it is slightly narrower than the column.
\caption{ Qualitative comparison of semantic segmentation results.}
\label{fig:sem} 
\end{figure}

\subsection{Ablation Study}
Standard fusion metrics assess the appearance of the fused image but do not
reveal whether modality-specific cues are integrated through the intended
pathways. We therefore evaluate CoGate on RoadScene from two complementary
perspectives. Table~\ref{tab:ablation} reports fusion quality,
Table~\ref{tab:ablation_behavior} measures the fused-image change induced by
suppressing an individual pathway, and Fig.~\ref{fig:ablation_qual} shows the
corresponding visual comparisons. Disabling $A_m$ replaces the learned
cross-modal unpredictability map with $|I_{ir}-I_{vi}|$, disabling $G_m$
replaces gated fusion with feature concatenation, and Bnd denotes the
evidence-dependent gate envelope in Eq.~\eqref{eq:evidence_gate}.

Suppressing pathway $m$ within $\Omega_m$ produces
$\Delta_m=I_{f,m}^{cf}(\Omega_m)-I_f$, which is compared with
$T_m=I_{\bar m}-I_f$ using
$\mathrm{RMag}=\overline{|\Delta_m|}_{\Omega_m}$,
$\mathrm{DirS}=
\frac{\langle\Delta_m,T_m\rangle_{\Omega_m}}
{\|\Delta_m\|_{\Omega_m}\|T_m\|_{\Omega_m}}$, and
$\mathrm{LocS}=
\frac{\overline{|\Delta_m|}_{\Omega_m}}
{\overline{|\Delta_m|}_{\Omega_m}
+\overline{|\Delta_m|}_{1-\Omega_m}}$.
RMag measures the dependence of the fused image on the pathway, DirS measures
whether the change follows the expected modality direction, and LocS measures
whether unrelated regions remain stable. DirS and LocS are interpreted at
comparable, non-negligible RMag values.

\textbf{\emph{Selective source integration.}}
Removing $\mathcal{L}_{MI}$ (\Rmnum{1}) or replacing $A_m$ with the direct
source difference (\Rmnum{2}) reduces all appearance metrics. Although
(\Rmnum{2}) retains a high LocS, its lower DirS shows that a localized change
does not necessarily correspond to the intended modality contribution.
Removing the gates (\Rmnum{3}) improves $Q_Y$ but reduces MI, $Q^{AB/F}$,
and FMI, indicating less selective source integration.

\textbf{\emph{Controlling source injection.}}
Configurations (\Rmnum{4})--(\Rmnum{6}) and the full model compare the
evidence-dependent envelope and intervention supervision, with their
pathway-suppression responses shown in Fig.~\ref{fig:cf_panel}. With the
envelope alone (\Rmnum{5}), the pathway is nearly inactive, limiting the
transfer of weak modality-specific cues. With supervision alone (\Rmnum{4}),
source-specific features are injected excessively without evidence-dependent
restriction. Although removing both (\Rmnum{6}) approaches the full model in
$Q^{AB/F}$ and FMI on RoadScene, it lowers MI and fails selective routing on
MSRS in Table~\ref{tab:mechanism}, yielding misaligned responses and noticeable
visible-pathway leakage. The full model avoids these under- and
over-integration regimes while achieving the best MI, $Q^{AB/F}$, and FMI.

\textbf{\emph{Global and regional fusion constraints.}}
The global objective maintains a measurable source contribution, whereas the
regional objective confines it spatially. Using either term alone
((\Rmnum{7}) or (\Rmnum{8})) reduces RMag, DirS, and LocS, confirming that
both are needed to preserve modality-specific cues without disturbing
unrelated fused-image regions.

\subsection{Fusion Mechanism Validation}
\label{sec:mechanism}

Beyond appearance-based metrics, we examine whether modality-dominant content
is preserved in the fused image through the corresponding pathways. All
diagnostics are conducted on the MSRS test set using trained checkpoints.
During suppression, the gates computed for the original fusion are held
fixed, so that the compared outputs differ only in one source-specific
pathway. Additional validations in the \emph{Appendix} show that $A_{ir}$ reduces daytime pedestrian support when visible cues are already available, whereas frozen-encoder probes confirm that $U_{ir}$ and $U_{vi}$ carry substantial modality-specific information beyond $Z_s$.
As shown in Table~\ref{tab:mechanism}, the full model achieves the highest
directional consistency while producing a negligible response to suppression
in low-evidence regions. Suppressing $U_{ir}$ substantially reduces the
contrast of the infrared-dominant pedestrian, whereas suppressing $U_{vi}$
has almost no effect. This indicates that the weak thermal target is retained
primarily through the infrared-specific pathway. Without the evidence
envelope (\Rmnum{4}), both pathways affect the target, indicating less
selective source integration. Without intervention supervision (\Rmnum{5}),
the infrared pathway contributes only weakly, while removing both components
(\Rmnum{6}) produces a misaligned response and substantially lower factual
contrast. Because neither pedestrian annotations nor contrast supervision is
used during training, these results connect pathway regulation directly to
the preservation of weak thermal cues in fusion.

\begin{table}[t]
\centering
\scriptsize
\renewcommand{\arraystretch}{1.15}
\setlength{\tabcolsep}{4pt}
\begin{adjustbox}{max width=\linewidth,center}
\begin{tabular}{c cc cc ccc}
\toprule
\multirow{2}{*}{\textbf{Config.}}
& \multicolumn{2}{c}{\textbf{Components}}
& \multicolumn{2}{c}{\textbf{Fusion Response}}
& \multicolumn{3}{c}{\textbf{Pedestrian Contrast}}\\
\cmidrule(lr){2-3}
\cmidrule(lr){4-5}
\cmidrule(lr){6-8}
& Bnd
& $\mathcal{L}_{cf}$
& $\mathrm{DirS}\uparrow$
& $R_{\mathrm{low}}^{\dagger}$ ($10^{-4}$)$\downarrow$
& $C_f$
& $\Delta C_{ir}$
& $\Delta C_{vi}$\\
\midrule
\Rmnum{4}
&
& \checkmark
& 0.2274
& 1.1
& 0.1340
& $-122.2\%$
& $+21.0\%$\\
\Rmnum{5}
& \checkmark
&
& 0.6400
& \textbf{0.2}
& 0.1310
& $-28.7\%$
& $+0.3\%$\\
\Rmnum{6}
&
&
& $-0.23$ 
& 3.8
& 0.0298
& $-110.1\%$
& $+10.1\%$\\
\midrule
\textbf{Ours}
& \checkmark
& \checkmark
& \textbf{0.6598}
& 0.3
& 0.1323
& $-91.7\%$
& \textbf{+0.1\%}\\
\bottomrule
\end{tabular}
\end{adjustbox}

\vspace{3pt}
{\footnotesize\raggedright
$^{\dagger}$\,$R_{\mathrm{low}}$ is the fused-image response to an
area-matched suppression placed in the lowest-evidence regions; $C_f$ is
the original pedestrian contrast, and $\Delta C_m$ is its relative change
after suppressing $U_m$.\par}
\caption{Fusion-specific pathway diagnostics on MSRS using quantities absent
from the training objective. Configurations follow
Table~\ref{tab:ablation}.}
\label{tab:mechanism}
\end{table}

\begin{table}[t]
\centering

\scriptsize
\renewcommand{\arraystretch}{1.15}
\setlength{\tabcolsep}{4pt}

\begin{adjustbox}{max width=\linewidth,center}
\begin{tabular}{@{}lcccccc@{}}
\toprule

\textbf{Method}
& \textbf{Per}
& \textbf{C.S}
& \textbf{Gua}
& \textbf{C.C}
& \textbf{Bump}
& \textbf{mIoU}
\\

\midrule

LDFusion~\cite{wang2025infrared}
& \underline{0.7015}
& 0.6303
& 0.6694
& \textbf{0.6095}
& 0.7105
& 0.6643
\\

DDBFusion~\cite{zhang2025ddbfusion}
& 0.6855
& 0.6563
& 0.7778
& 0.5791
& 0.7168
& 0.6831
\\

FreeFusion~\cite{zhao2025freefusion}
& 0.6940
& 0.5913
& 0.7100
& 0.5455
& 0.6594
& 0.6400
\\

GIFNet~\cite{cheng2025one}
& 0.6734
& 0.6299
& 0.7059
& 0.5802
& 0.6772
& 0.6533
\\

CrossFuse~\cite{li2024crossfuse}
& 0.6673
& 0.6678
& \textbf{0.7972}
& 0.6029
& 0.6728
& 0.6816
\\

LUT-Fuse~\cite{yi2025lut}
& 0.6875
& 0.6229
& 0.7489
& 0.6007
& \textbf{0.7355}
& 0.6791
\\

ISF~\cite{wang2026multi}
& \textbf{0.7018}
& 0.6153
& 0.7109
& 0.5993
& 0.7090
& 0.6672
\\

A2RNet~\cite{li2025a2rnet}
& 0.6973
& 0.6511
& 0.7552
& 0.5948
& 0.6747
& 0.6746
\\

EMMA~\cite{zhao2024equivariant}
& 0.6878
& 0.6613
& 0.7750
& 0.6022
& 0.6961
& \underline{0.6845}
\\

LRRNet~\cite{li2023lrrnet}
& 0.6816
& \underline{0.6689}
& 0.7247
& 0.6000
& \underline{0.7282}
& 0.6807
\\

CAMF~\cite{tang2023camf}
& 0.6911
& 0.6359
& 0.7694
& 0.5590
& 0.6540
& 0.6619
\\

\midrule

\textbf{Ours}
& 0.6984
& \textbf{0.6736}
& \underline{0.7799}
& \underline{0.6052}
& 0.7236
& \textbf{0.6961}
\\

\bottomrule
\end{tabular}
\end{adjustbox}
\caption{Semantic segmentation results on MSRS. The best and second-best
results are shown in \textbf{boldface} and \underline{underlining},
respectively.}

\label{tab:segmentation_comparison}
\end{table}

\subsection{Semantic Segmentation Evaluation}
Following the experimental configuration in
\cite{wang2025degradation,wang2026multi}, we evaluate the fused images on
the MSRS semantic segmentation task. As reported in
Table~\ref{tab:segmentation_comparison}, CoGate achieves the highest mIoU
and ranks among the top two in three of the five reported categories,
indicating stronger overall preservation of task-relevant information,
although it does not dominate every class.
Fig.~\ref{fig:sem} presents representative daytime and nighttime scenes.
Across both illumination conditions, CoGate produces complete and spatially
coherent predictions, whereas several competing methods miss target regions
or recover only fragmented masks. The difference is particularly evident at
night, where a distant pedestrian appears as a weak thermal response and is
heavily blurred in the visible input. CoGate retains sufficient thermal
evidence to recover the complete target. These examples show that preserving
weak and modality-dominant cues in the fused image benefits downstream
perception under varying illumination.

\section{Conclusion}
\label{sec:conclusion}
Separating modality-specific representations does not ensure selective
transfer to the fused image. CoGate addresses this gap by estimating
candidate support via cross-modal conditional unpredictability, gating
source-specific injection, and constraining pathway effects through global
and regional suppression. Experiments demonstrate consistent fusion-quality
gains and the highest segmentation mIoU, showing that explicit contribution
regulation better preserves weak thermal saliency and visible details without
redundant or diffuse fusion.

\section*{Acknowledgments}
This work was supported by the National Natural Science Foundation of China under Grant No. 62162065; the Yunnan Province Visual and Cultural Innovation Team under Grant No. 202505AS350009; the Yunnan Fundamental Research Key Projects Grant No. 202601AS070109; the Joint Special Project Research Foundation of Yunnan Province under Grant No. 202401BF070001023; the Youth Project of the Key Scientific Research Program of Higher Education Institutions in Henan Province under Grant No. 27AQ520015; and the Nanyang Normal University Doctoral Special Project under Grant No. 261103.

\bibliography{aaai2027}


\end{document}